\documentclass[journal]{IEEEtran}
\usepackage{cite}
\usepackage{amsmath,amssymb,amsfonts}
\usepackage{algorithmic}
\usepackage{algorithm}
\usepackage{array}
\usepackage{graphicx}
\usepackage{textcomp}
\usepackage{stfloats}
\usepackage{url}
\usepackage{verbatim}
\usepackage{multirow}
\usepackage{siunitx}
\DeclareGraphicsExtensions{.pdf,.png,.jpg}
\newcommand{\ours}{ShiftBack}
\newcommand{\Ours}{ShiftBack}
\newcommand{\pizf}{$\pi_{0.5}$}
\newcommand{\piz}{$\pi_0$}
\newcommand{\oft}{OpenVLA-OFT}
\newcommand{\Delt}{\boldsymbol{\Delta}}
\newcommand{\vu}{\mathbf{u}}
\newcommand{\vg}{\mathbf{g}}
\newcommand{\vr}{\mathbf{r}}
\newcommand{\vp}{\mathbf{p}}
\newcommand{\proj}{\Pi}
\newcommand{\lift}{\Pi^{-1}}
\newtheorem{proposition}{Proposition}

\begin{document}

\title{ShiftBack: Coordinated Spatial and Visual Correction for Imitation-Learned Robot Manipulation}

\author{Xinjian~Deng$^{1}$, Zhixiang~Wang$^{1}$, Yifeng~Zhang$^{1}$, Jingsong~Liang$^{2}$, Shizhe~Zhang$^{2}$, Zhenxi~Dai$^{1}$, Maurice~Alexander~Purnawan$^{1}$, Junkai~Lu$^{1}$, Yuhong~Cao$^{1}$, Chengyang~He$^{1,*}$, and Guillaume~Adrien~Sartoretti$^{1}$\\[0.5ex]
{\normalsize $^{1}$National University of Singapore, Singapore\\
$^{2}$Nanyang Technological University, Singapore}%
\thanks{$^{*}$Corresponding author: Chengyang He (e-mail: hechengyang@nus.edu.sg).}%
}

\maketitle

\begin{abstract}
In robotic manipulation, imitation-learned policies typically perform well in in-distribution (ID) layouts but struggle with out-of-distribution (OOD) object configurations.
Adapting these policies to new layouts often requires substantial additional data collection and policy retraining, even when the manipulation task remains unchanged.
We propose \Ours{}, an inference-time method that brings the inputs of a frozen manipulation policy back within its training distribution through inexpensive, coordinated corrections to the robot's starting pose and visual observations.
\Ours{} first extracts spatial references for grasping and placement from gripper events in the original demonstrations.
At test time, we use an open-vocabulary object detector (OWLv2) to localize the target object and placement destination, and estimate their spatial displacements using a calibrated third-person camera and the demonstrated grasp and release heights, without requiring depth sensing or additional manual annotations.
Based on the estimated displacement, we reposition the robot arm's starting pose and translate the third-person images to align the target object with its location in the demonstrations.
Once the object is grasped, the same procedure is applied to the placement destination.
Across the four LIBERO-Pro relocation suites, \Ours{} substantially improves the OOD success rates of frozen $\pi_{0.5}$ from 16/46/34/7\,\% to 74/70/50/17\,\% with no measurable loss on ID layouts, with gains extending to four other manipulation policies.
On a real Franka robot, \Ours{} increases successful trials from 1/10 to 7/10 under object relocation and from 0/10 to 7/10 under placement-target relocation, without additional demonstrations or retraining.
Code and videos: \url{https://github.com/ThoughtToTorque/ShiftBack}.

\end{abstract}


\bstctlcite{IEEEexample:BSTcontrol}

\section{Introduction}
\label{sec:intro}

\begin{figure}[!t]
\centering
\includegraphics[width=\columnwidth]{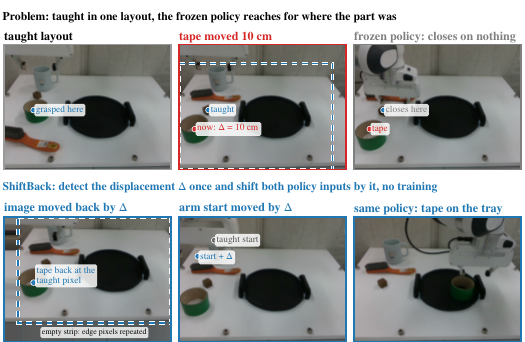}
\caption{
Shifting the input back on the robot, seen by the third-person camera. 
Top: when the tape is moved by \SI{10}{cm} (blue ring: taught position; red ring: detected position), the frozen policy closes its gripper where the tape used to be. 
Bottom: \Ours{} shifts the third-person image so that the tape appears at the taught pixel (dashed box; the vacated strip is filled with edge pixels) and starts the arm from a pose moved by the same \SI{10}{cm} (grey ring: taught start; blue ring: new start); the same frozen policy grasps the tape and places it on the tray. 
The same correction is applied at gripper closure when the placement target is relocated.
}
\vspace{-0.5cm}
\label{fig:teaser}
\end{figure}

\IEEEPARstart{D}{emonstration-based} learning enables industrial robots to acquire manipulation skills directly from human demonstrations.
A manipulation policy is then trained to perform the task autonomously \cite{hernandez2023lfdreview}.
From compact vision-based policies to recent vision-language-action (VLA) models being explored in industrial settings \cite{li2025vlaindustry}, learned policies can achieve reliable manipulation performance on in-distribution (ID) layouts encountered during training. 
However, layouts often change in industrial production, as parts may arrive at different positions between batches and workstations may be reconfigured to meet changing production requirements \cite{gaspar2020reconcell}, leading to out-of-distribution (OOD) policy inputs.
Even when the task remains unchanged, adapting a learned policy to a new layout often requires additional demonstrations and computationally expensive policy retraining or fine-tuning.

Following a layout change, a policy may still reach towards the object's demonstrated position and close the gripper around nothing, then either move the empty gripper to the placement destination or repeatedly attempt the failed grasp (Fig.~\ref{fig:teaser}). 
On the LIBERO-Pro benchmark \cite{liberopro2025}, where objects are relocated from their demonstrated positions, the released \pizf{} policy \cite{pi05} achieves only 7--46\,\% success across the four relocation suites in our measurements, compared with 98\,\% on the original layouts. 
The benchmark also reports zero success for \piz{} \cite{black2024pi0} and OpenVLA \cite{kim2024openvla} under the same relocation settings. 
Similarly, on our Franka robot, exchanging the instructed object with its neighbouring object reduces the success rate of a fine-tuned policy to 1 out of 10 trials. 
These failures raise a question: can a learned manipulation policy retain its demonstrated behavior when only the spatial layout changes?
Such relocations change the spatial relationships between the robot and its targets, pushing the policy inputs outside the training distribution even though the underlying manipulation skill may still be applicable.

Existing approaches to spatial generalisation in robotic manipulation can broadly be divided into training-based policy adaptation and inference-time intervention on frozen policies. 
Training-based approaches improve spatial generalisation by incorporating geometric information into policy inputs \cite{tsai2026point}, generating demonstrations across different object configurations \cite{mandlekar2023mimicgen}, or introducing translation-equivariant representations into the policy architecture \cite{zeng2020transporter}. 
These approaches modify the policy, its training data, or its architecture, and their improvements may not transfer consistently across different types of perturbations \cite{xu2026vlaretain}.
Inference-time approaches, on the other hand, preserve the learned policy but introduce additional mechanisms to accommodate changes in the execution environment. 
These include replanning with affordance fields \cite{xu2026afi}, guiding policy sampling using vision-language models \cite{liu2026vls}, coordinating policy execution through language-model-based planners \cite{harnessvla2026,li2026fitmac}, and adjusting the robot to object-dependent pre-contact poses \cite{zhang2026reguide}. 
However, these approaches generally rely on additional planning or intervention mechanisms to guide policy execution in new layouts. Rather than guiding a policy to operate under OOD conditions, can we instead bring its inputs back within the training distribution using only the original demonstrations and a calibrated third-person camera?

To this end, we propose \Ours{}, an inference-time framework that jointly corrects the robot's execution configuration and third-person visual observations while keeping the manipulation policy frozen. 
We consider a workcell equipped with a third-person camera fixed relative to the robot base and calibrated to the robot, together with a wrist-mounted camera whose viewpoint moves with the gripper. 
As shown in Fig.~\ref{fig:method}, \Ours{} operates in three steps.
First, we extract reference positions for grasping and placement from the original demonstrations by averaging the gripper positions at closing and opening events, respectively.
Second, at test time, we detect the target object and placement surface in the initial third-person image.
Their horizontal displacements are estimated by projecting the corresponding camera rays onto the grasp and release planes obtained from the demonstrations, without depth sensing.
Third, we shift the robot's starting pose according to the estimated object displacement and translate the third-person images to align the object with its demonstrated image location.
Once the object is grasped, we apply the same correction based on the displacement of the placement target, moving the arm with the grasped object and updating the image translation accordingly.
The manipulation policy remains frozen throughout, requiring no additional training.

The proposed correction builds on the fact that the policy predicts relative gripper displacements from its current observations. By shifting the arm's starting position according to the object displacement and translating the third-person image in the opposite direction, we recover the spatial relationships of the ID layout, bringing the policy inputs closer to their training distribution and allowing the policy to reproduce the learned motion at the new object location. The wrist-camera observations require no explicit correction, as the camera moves with the arm. We establish the exactness of this correction under idealised assumptions and derive error bounds for perspective projection, localisation noise, and calibration errors. These bounds also inform the minimum displacement for which correction is beneficial.

Across the four LIBERO-Pro relocation suites, our method improves the OOD success rates of \pizf{} from 16/46/34/7\,\% to 74/70/50/17\,\% without performance loss on the original layouts, and also improves four other manipulation policies. Real-world experiments on a Franka robot show an increase in successful trials from 1/10 to 7/10 under object relocation and from 0/10 to 7/10 under placement-target relocation.

Our current framework addresses horizontal translations of objects and placement targets rather than arbitrary changes in object pose. 
We examine its sensitivity to height variations and object rotations in Section~\ref{sec:stress} and discuss localisation failures involving visually similar objects in Section~\ref{sec:limits}.

The main contributions of this paper are as follows:

\begin{enumerate}
    \item We propose \Ours{}, an inference-time method that brings policy inputs back within their training distribution through inexpensive, coordinated corrections to the robot's starting pose and third-person visual observations. The method handles object and placement-target relocations without modifying the learned manipulation policy (Section~\ref{sec:method}).
    
    \item  We introduce a demonstration-based displacement estimation approach that extracts grasp and release references from gripper events in the original demonstrations and estimates target displacements using a calibrated third-person camera, without manual object-pose annotations or depth sensing (Section~\ref{sec:method}). 
    
    \item We establish the theoretical conditions under which the correction is exact and derive error bounds for perspective projection, localisation, and calibration.
    We evaluate \Ours{} across five manipulation policies in simulation and further demonstrate its applicability on a real Franka robot (Sections~\ref{sec:principle}, \ref{sec:exp}, and~\ref{sec:real}).
    
\end{enumerate}

\section{Related Work}
\label{sec:related}

\subsection{Demonstration-Taught Manipulation in Industry}
Learning from demonstration allows shop-floor staff to program a robot without robotics experts; Hernandez Moreno et al. \cite{hernandez2023lfdreview} identify mass customisation as its main driver, and Yan et al. \cite{yan2023tiipeg} learn multi-peg-in-hole assembly from demonstrations. Reconfigurable cells make the physical set-up of a new layout fast \cite{gaspar2020reconcell}, whereas re-teaching the learned policy for that layout remains slow. Vision-language-action models are now being evaluated for industrial tasks \cite{li2025vlaindustry} and served to factory robots from edge servers \cite{adamopoulos2026serving}.

\subsection{Spatial Generalisation Through Training}
Robustness to translation has been built into the network, as in Transporter networks \cite{zeng2020transporter}; into the data, by synthesising demonstrations at new object poses \cite{mandlekar2023mimicgen}; and, for VLAs, into the representation, by injecting a grounded 3D point into the action head \cite{tsai2026point}. All of these change the policy or its training data, and Xu et al. \cite{xu2026vlaretain} show that tuning a VLA for one kind of change loses performance on others. Our approach follows the logic of learned canonicalisation \cite{kaba2023canon}: rather than training a model to handle OOD inputs, we transform its inputs to bring them back within the distribution on which it was trained.

\subsection{Inference-Time Intervention on Frozen Policies}
VLS \cite{liu2026vls} steers the sampling of a flow-matching policy with a reward from a vision-language model (VLM) and gains about 11 points over its fine-tuned \pizf{} base on LIBERO-Pro position changes. AFI \cite{xu2026afi} detects from the arm's own motion that the policy is stuck in a memorised path, moves the arm back and re-ranks candidate actions with a 3D affordance field. Harness VLA \cite{harnessvla2026} and FIT-MAC \cite{li2026fitmac} wrap the policy in language-model agents equipped with hand-written motion primitives, RGB-D perception, or a grounder and a verifier. ReGuide \cite{zhang2026reguide} is the closest to ours: from demonstration statistics it moves the gripper to a pre-contact pose above the instructed object, using 3D object poses, and then hands control to the frozen policy. Our start-pose shift shares this idea, and Section~\ref{sec:mechanism} implements the move-to-object variant with our own grasp points as a control. Our method nevertheless differs from ReGuide in three respects. First, we move the start pose \emph{by} the displacement rather than \emph{to} the object, so that the policy still performs its whole demonstrated approach. Second, we also shift the third-person image, and we apply both corrections a second time for the destination. Third, we need neither a depth camera nor object poses.

\subsection{Measuring Memorisation}
LIBERO \cite{liu2023libero} fixes one layout per task, which a policy can memorise, consistent with recent analyses identifying action memorisation in diffusion policies under OOD observations \cite{he2026demystifying}. LIBERO-Pro \cite{liberopro2025} and LIBERO-Plus \cite{fei2025liberoplus} construct the perturbations we use, and we adopt the paired evaluation advocated by Sawada and Kasahara \cite{sawada2026paired}.

\section{Problem and Principle}
\label{sec:principle}

In this section, we state the principle of the method and derive when it is exact, how large its errors are, and how the correction threshold is chosen.

\subsection{Setting}
A workcell contains an arm whose gripper position is $\vp_t\in\mathbb{R}^3$, a third-person camera that is fixed in the cell and calibrated to the robot base, so that its projection $\proj:\mathbb{R}^3\to\mathbb{R}^2$ from robot coordinates to pixels is known, and an uncalibrated wrist camera mounted on the gripper. A \emph{layout} $S$ is the set of object positions on the table. A policy $\pi$ reads the third-person image $I_t$, the wrist image $I^{w}_t$, optionally the arm's own state $\mathbf{s}_t$ and a task description $\ell$, and returns a short sequence of gripper motions $\mathbf{a}_{t:t+H}$, each a small displacement. It was trained by imitation learning in one layout $S^{\star}$ per task, with a few centimetres of variation, defining the ID layouts considered here. At test time the instructed object (and possibly the placement surface) has moved: the layout is $S=S^{\star}+\Delt$ for a horizontal displacement $\Delt=(\Delta_x,\Delta_y,0)$ outside the range encountered during training, resulting in an OOD layout. We keep $\pi$ frozen and write the closed loop as $\vp_{t+1}=\vp_t+\mathbf{a}_t$, $I_t=\mathcal{R}(S_t,\vp_t)$ and $I^{w}_t=\mathcal{R}^{w}(S_t-\vp_t)$, where $\mathcal{R}$ denotes the rendering of the third-person camera and $\mathcal{R}^{w}$ that of the wrist camera, which observes the scene relative to the gripper. The gripper open/close command is one component of $\mathbf{a}_t$.

\subsection{Shifting the Input Back}
Let $\delta\vu(\Delt)=\proj(\mathbf{x}_0+\Delt)-\proj(\mathbf{x}_0)$ be the number of pixels by which a reference table point $\mathbf{x}_0$ moves in the image under $\Delt$. To recover the policy inputs associated with the ID layout, \Ours{} runs the frozen policy on transformed inputs,
\begin{equation}
\label{eq:wrap}
\vp_0\leftarrow\vp_0+\Delt,\qquad
\tilde I_t=\mathcal{T}_{-\delta\vu}(I_t),\qquad
\tilde{\mathbf{s}}_t=\mathbf{s}_t-\Delt,
\end{equation}
with the wrist image unchanged, $\tilde I^{w}_t=I^{w}_t$, where $\mathcal{T}_{\mathbf{d}}$ moves an image by $\mathbf{d}$ pixels. In other words, the arm starts where it would have started had the whole table moved with the object.

\begin{proposition}[Exact case]
\label{prop:exact}
Assume (a) the actions are gripper displacements, the translated trajectory stays within reach, and contact behaves the same when gripper and scene are translated together; (b) every element of the scene, including the support surface, is displaced by the same $\Delt$; (c) the third-person camera satisfies $\mathcal{R}(S_t+\Delt,\vp_t+\Delt)=\mathcal{T}_{\delta\vu}\mathcal{R}(S_t,\vp_t)$ for every scene and pose along the trajectory (exact for an orthographic camera; Section~\ref{sec:residual} gives the residual for a perspective one); (d) $\pi$ is a deterministic function of its current inputs and of a noise draw that is held fixed. Then the closed-loop trajectory of the wrapped policy in layout $S^{\star}+\Delt$ is the demonstrated-layout trajectory of $\pi$ translated by $\Delt$: $\tilde\vp_t=\vp_t+\Delt$ for all $t$, with the same actions and gripper events.
\end{proposition}
\emph{Proof sketch.} At the first step, the inputs of the policy equal those of the demonstrated layout, since the third-person image has been moved back by (c), the wrist camera observes the same scene relative to the gripper, and the state is expressed in the demonstrated frame. By (d), the policy returns the demonstrated action, so after the step the arm and, by (a), the scene are again the demonstrated ones translated by $\Delt$; induction over the steps completes the proof.

Proposition~\ref{prop:exact} formalises the idea of canonicalisation \cite{kaba2023canon}: under the stated assumptions, the policy inputs in an OOD layout are mapped exactly back to those of the ID layout. Three design decisions follow. (i) Image and start pose must \emph{both} be shifted: moving only the image leaves the replayed trajectory $\Delt$ away from the object, and moving only the arm leaves the object at a pixel the policy has never seen. (ii) The wrist image needs no change, because the wrist camera moves with the gripper. (iii) A policy that reads the arm's own position must have that reading shifted; the released \pizf{} does not read it (its outcome does not change when the state is moved by \SI{27}{cm}). Section~\ref{sec:mechanism} tests (i) and Section~\ref{sec:plus} tests (iii). Assumptions (b) and (c) hold only approximately: on the benchmark only the instructed objects move, an object resting at a different height also violates (b), and (c) fails for a perspective camera. The next two subsections quantify these errors.

\subsection{Error of the Image Shift}
\label{sec:residual}
\begin{figure*}[!t]
\centering
\includegraphics[width=\textwidth]{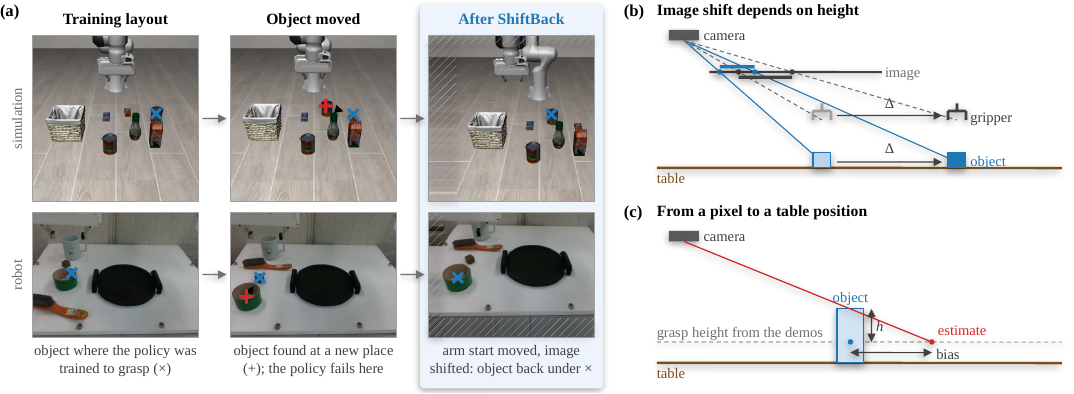}
\caption{Principle of \Ours{} and its two error terms. Shifting the arm's start and the third-person image back puts the moved object where the policy was trained to see it; the correction is exact on the grasp plane and approximate above it. (a) Simulation (top) and robot (bottom): the training layout, the object moved to a new place, and the policy's input after the correction (hatched: border filled by repeating the edge pixels); the wrist view needs no change. (b) Side view: the same table move $\Delta$ shifts the image of the object and of the higher gripper by different amounts, so after the image shift the gripper is only near its training pixel (Section~\ref{sec:residual}). (c) Side view: the table position is read where the camera ray through the detected pixel meets the demonstrated grasp height; an object taller by $h$ gives a bias along the line of sight, and a pixel error moves the estimate in the same way (Section~\ref{sec:lift}).}
\label{fig:principle}
\end{figure*}

Under perspective projection, a horizontal translation of the scene does not produce a uniform translation of the third-person image, since points at different heights move by different numbers of pixels. For a pinhole camera, the difference between the true image displacement of a point and the uniform shift $\delta\vu$ is zero on the grasp plane at the reference point and grows, to first order, in proportion to the point's height above that plane and to $|\Delt|$, with a slope set by the elevation and range of the third-person camera. Fig.~\ref{fig:principle}b illustrates this residual, and Fig.~\ref{fig:errors}a,b map it over the workspace from the camera matrices. It matters most for the arm, which moves well above the grasp plane. After the start-pose shift, the gripper reappears in the shifted image near, but not exactly at, its demonstrated pixel: by about \SI{7}{px} on the simulation camera (\SI{256}{px} wide, gripper \SI{0.19}{m} above the table, \SI{25}{cm} displacement; the benchmark moves objects by 27 to \SI{60}{cm}) and by \SIrange{13}{42}{px} on the real camera (\SI{640}{px} wide, closer and lower) for displacements of 9 to \SI{20}{cm}. Table points away from the reference point are mis-shifted as well, by up to \SI{58}{px} at the corners of the simulated workspace. The shifted image is therefore exact for the object, approximate for the arm and inaccurate for distant objects, which explains why the start-pose shift accounts for most of the improvement (Table~\ref{tab:ablation}).

\subsection{Error of the Displacement Estimate}
\label{sec:lift}
\begin{figure}[!t]
\centering
\includegraphics[width=\columnwidth]{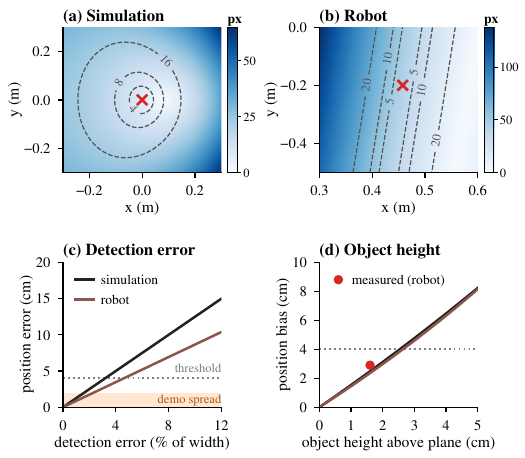}
\caption{Size of the two error terms on the simulation and robot cameras, computed from their calibration. The image shift is exact near the grasp point and the position error stays below the threshold for detection errors of a few per cent of the image width and for objects up to about \SI{2.5}{cm} above the grasp plane. (a), (b) Error of the uniform image shift over the table (px): colour at the gripper's start height, dashed contours on the grasp plane; $\times$ marks the reference point; displacement \SI{25}{cm} (simulation) and \SI{20}{cm} (robot). (c) Position error caused by a detection error, with the \SI{4}{cm} threshold (dotted) and the spread of the demonstrations (shaded). (d) Position bias for an object taller than the grasp plane; dot: bias measured on the robot for the \SI{1.6}{cm} tape.}
\label{fig:errors}
\end{figure}

The displacement is read from two pixels and the demonstrated grasp height $z_g$: $\Delt=\lift_{z_g}(\hat\vu)-\lift_{z_g}(\bar\vu)$, live minus demonstrated, where $\lift_{z}(\vu)$ is the point at which the ray of the third-person camera through pixel $\vu$ meets the plane $Z=z$. This estimate is affected by three error sources. Let $\mathbf{J}=\partial\lift_{z_g}/\partial\vu$ be the pixel-to-table Jacobian at the live pixel, $d$ the horizontal distance and $H-z_g$ the height of the camera above the grasp plane. Then (i) a pixel error $\boldsymbol\epsilon$ in $\hat\vu$ gives a displacement error $\mathbf{J}\boldsymbol\epsilon$; (ii) an object grasped at height $z_g+h$ gives a bias of magnitude $\approx h\,d/(H-z_g)$ along the camera's line of sight; (iii) a relative focal-length error $e$ gives a displacement error of about $e\,|\Delt|$, and an error in the camera's position gives none, since $\Delt$ is a difference of two lifted points. For our two cameras $|\mathbf{J}|$ is \SIrange{0.35}{0.63}{cm/px} in simulation and \SIrange{0.10}{0.17}{cm/px} on the robot; the height bias is \SI{2.4}{cm} per \SI{1.6}{cm} of height in both; a \SI{5}{\percent} focal error turns \SI{20}{cm} into about \SI{19}{cm}. Section~\ref{sec:envelope} tests (i) with pixel noise and (iii) with perturbed calibration; Fig.~\ref{fig:errors}c,d plots (i) and (ii) for both cameras.

\subsection{Robustness to Small Displacements}
\label{sec:threshold}
\Ours{} remains effective even without a minimum-shift threshold ($\tau=0$), with only 5 of 300 paired episodes changing from success to failure on the demonstrated layouts (Section~\ref{sec:envelope}). Nevertheless, we introduce a threshold $\tau$ (eq.~\eqref{eq:deadband}) to avoid unnecessary corrections, and its choice is guided by the error terms of Section~\ref{sec:lift} and the tolerance of the policy itself. On the one hand, $\tau$ must exceed the displacement measured when nothing has moved, namely the demonstration jitter plus the localiser error plus the calibration bias at zero displacement, to minimise unnecessary corrections on the demonstrated layout. On the other hand, $\tau$ should remain below the displacement that the frozen policy absorbs on its own, measured in Section~\ref{sec:envelope}, to avoid leaving displacements beyond the policy's tolerance uncorrected. In simulation, this window is wide, with a jitter of \SIrange{1}{2}{cm}, a localiser error of about one pixel (\SI{0.6}{cm}), no calibration error, and a policy that absorbs \SI{7}{cm}, so that $\tau=\SI{4}{cm}$ lies well inside it (Section~\ref{sec:envelope} sweeps $\tau$). On the robot, the window is narrower, with a jitter of \SI{\pm1}{cm} and a calibration uncertainty of about \SI{5}{\percent}, and the same value of \SI{4}{cm} is used without modification.

\section{Method and Implementation}
\label{sec:method}

\begin{figure*}[!t]
\centering
\includegraphics[width=\textwidth]{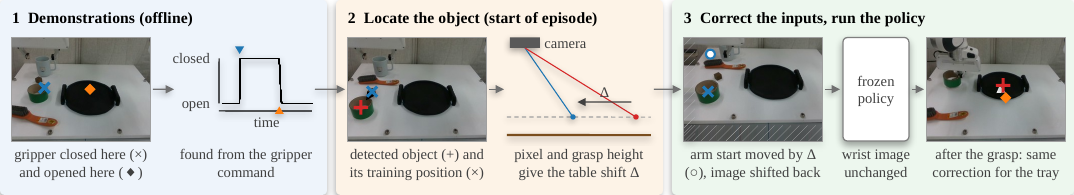}
\caption{\Ours{} on the robot. (1)~Offline, the gripper command of each demonstration marks when the gripper closed and opened; the averaged gripper positions at these moments, seen in the third-person camera, are the training grasp ($\times$) and release ($\blacklozenge$) points. (2)~At the start of an episode one detection gives the object's pixel ($+$); the camera ray through it, cut at the demonstrated grasp height, gives the table shift $\Delta$ without a depth camera. (3)~The arm's start is moved by $\Delta$ and the third-person image is shifted back before every policy call; the wrist image and the policy are unchanged. When the gripper closes, the same correction is applied for the placement surface; the last frame is from a trial in which the tray had been moved.}
\label{fig:method}
\end{figure*}

\Ours{} uses the original demonstrations as spatial references to bring policy inputs in OOD layouts back within their training distribution. The only calibration required is that of the third-person camera, namely its intrinsics and its pose relative to the robot base, obtained once per workcell by any standard procedure (on our robot, from the demonstrations themselves, Section~\ref{sec:real}). Fig.~\ref{fig:method} illustrates every stage of the method, and Algorithm~\ref{alg:shiftback} summarises it.

\subsection{Demonstrated Grasp and Release Points}
Each demonstration $d$ logs the commanded gripper state $a^{g}_t\in\{-1,+1\}$ and the gripper position $\vp_t$; $D$ is the number of demonstrations. The $k$-th closing event $t^{c}_k$ is the first step after the previous opening at which the command has switched to closed and stays closed for three steps, and the $k$-th opening event $t^{o}_k$ is defined likewise. The grasp and release points of a task are the means over the $D$ demonstrations of the gripper position at these events,
\begin{equation}
\label{eq:anchor}
\bar\vg_k=\tfrac{1}{D}\textstyle\sum_d \vp^{(d)}_{t^{c}_k},\qquad
\bar\vr_k=\tfrac{1}{D}\textstyle\sum_d \vp^{(d)}_{t^{o}_k},
\end{equation}
with standard deviations of \SIrange{1}{2}{cm} on the benchmark and \SI{0.5}{cm} on the robot. Their pixels in the third-person image are $\bar\vu_k=\proj(\bar\vg_k)$ and $\bar\vu^{r}_k=\proj(\bar\vr_k)$. These are positions of the gripper, not of the object, so no object pose is measured and nothing is labelled by hand; per task, \Ours{} stores only these points, their pixels and their heights.

\subsection{Localisation and the Planar Lift}
At the start of an episode, a localiser $f$ returns the pixel $\hat\vu=f(I_0,\phi)$ of the phrase $\phi$ naming the instructed object in the first frame $I_0$, and $\hat\vu^{r}=f(I_0,\phi^{r})$ for the placement surface. Both phrases are read from the task instruction (``pick up the $X$ and place it in the $Y$''). On the benchmark, $f$ is the open-vocabulary detector OWLv2 \cite{minderer2023owlv2}, fine-tuned to predict a point for a phrase on the first frames of the demonstrations, labelled with each demonstration's projected grasp point $\proj(\vp_{t^{c}_1})$ (or release point for the release model). Because the demonstration layouts are nearly identical, the labelled patch is pasted at random positions during fine-tuning, so that the localiser cannot simply memorise one pixel. On the robot, the released OWLv2 is used without fine-tuning.

Converting a pixel offset into a table displacement normally requires the distance to the object, which a depth camera would supply. We instead use the height $\bar g_{k,z}$ at which the object was grasped in the demonstrations, assuming that the object rests on the same table as before. Let $\lift_{z}(\vu)$ be the point at which the ray of the third-person camera through $\vu$ meets the horizontal plane $Z=z$. Then
\begin{equation}
\label{eq:lift}
\Delt_k=\lift_{\bar g_{k,z}}(\hat\vu_k)-\lift_{\bar g_{k,z}}(\bar\vu_k),\quad \Delta_{k,z}\leftarrow 0,\quad \delta\vu_k=\hat\vu_k-\bar\vu_k ,
\end{equation}
are the object's displacement from its demonstrated position and its pixel displacement, whose errors are analysed in Section~\ref{sec:lift}. A minimum-shift threshold switches the correction off when the measured displacement is within what the demonstrations already cover,
\begin{equation}
\label{eq:deadband}
\Delt_k\leftarrow\mathbf{0},\ \delta\vu_k\leftarrow\mathbf{0}\quad\text{if}\ \|\Delta_{k,xy}\|<\tau,
\end{equation}
with $\tau=\SI{4}{cm}$ in every experiment (Section~\ref{sec:threshold}). Both the grasp and the release displacement are computed once, from the first frame, before the policy is queried.

\subsection{Pick-Side Correction}
\label{sec:shifts}
\emph{Start pose.} Before the first policy query, the gripper is moved from its home position $\vp_0$ to $\vp_0+\Delt_1$ with the fingers open. On the benchmark, this move is a proportional servo through the policy's own action interface, and on the robot a single motion command. The arm moves \emph{by} the displacement, not \emph{to} the object, restoring the relative starting position of the arm and object in the ID layout so that the policy can still perform its whole demonstrated approach.

\emph{Image.} Every third-person frame passed to the policy is shifted by the pixel offset, and the vacated strip is filled by repeating the border pixels,
\begin{equation}
\label{eq:shift}
\tilde I_t[\mathbf{x}]=I_t\!\left[\operatorname{clip}(\mathbf{x}+\delta\vu_k)\right],
\end{equation}
so that the object detected at $\hat\vu_k$ appears at its demonstrated pixel $\bar\vu_k$, bringing the third-person observation closer to those encountered during training (Fig.~\ref{fig:teaser}, bottom left). The wrist image is never changed. For a policy that reads the arm's own position, $\Delt_1$ is subtracted from that reading; the released \pizf{} does not read it and needs no state correction.

\subsection{Placement-Side Correction and Later Stages}
Since the placement surface can move independently of the object, \Ours{} applies both corrections a second time at the first gripper closure, which is detected online by the same three-step rule as in the demonstrations. The arm correction now becomes a carry: the held object is lifted to the demonstrated transit height, moved by $\Delt^{\mathrm{pl}}-\Delt_1$ (the policy has already absorbed $\Delt_1$; $\Delt^{\mathrm{pl}}$ is \eqref{eq:lift} evaluated with the release point and height) and lowered to just above its grasp height. The image shift then switches from the grasp offset to the release offset $\delta\vu^{\mathrm{pl}}=\hat\vu^{r}_1-\bar\vu^{r}_1$ for all later frames, so that the destination appears at its demonstrated pixel. Together with the arm correction, this brings the policy inputs closer to their training distribution for the placement stage, allowing the policy to complete the placement at the new destination. On tasks with several gripper cycles, the same step repeats at every opening event: the arm is moved to the demonstrated end-of-stage pose plus the displacement of the next stage, computed by \eqref{eq:lift} from that stage's grasp point and height, so that errors from earlier stages do not accumulate. A task whose demonstrations reach the first closure only late, because that grasp belongs to a later sub-task, is not shifted on the pick side.

\begin{algorithm}[!t]
\caption{\Ours{} for one episode}
\label{alg:shiftback}
\footnotesize
\begin{algorithmic}[1]
\REQUIRE frozen $\pi$; grasp/release points $\bar\vu_k,\bar\vu^{r}_k,\bar\vg_k$ from \eqref{eq:anchor}; localiser $f$; threshold $\tau$
\STATE $I_0\leftarrow$ first frame; \ $\hat\vu_1\leftarrow f(I_0,\phi)$, \ $\hat\vu^{r}_1\leftarrow f(I_0,\phi^{r})$
\STATE $\Delt_1,\delta\vu_1\leftarrow$ \eqref{eq:lift}, \eqref{eq:deadband}; \ likewise $\Delt^{\mathrm{pl}},\delta\vu^{\mathrm{pl}}$ from $\bar\vu^{r}_1,\hat\vu^{r}_1$
\STATE move the gripper to $\vp_0+\Delt_1$, fingers open
\STATE $k\leftarrow 1$; \ $\delta\vu\leftarrow\delta\vu_1$
\FOR{$t=1,2,\dots$}
  \STATE $\tilde I_t\leftarrow I_t$ moved by $\delta\vu$ \eqref{eq:shift}; \ $\tilde{\mathbf{s}}_t\leftarrow\mathbf{s}_t-\Delt_1$ if $\pi$ reads state
  \STATE $\mathbf{a}_{t:t+H}\leftarrow\pi(\tilde I_t, I^{w}_t,\tilde{\mathbf{s}}_t,\ell)$; execute the first steps
  \IF{gripper-close event $t^{c}_k$ detected}
     \STATE carry the held object by $\Delt^{\mathrm{pl}}-\Delt_1$ (lift, move, lower); $\delta\vu\leftarrow\delta\vu^{\mathrm{pl}}$
  \ELSIF{gripper-open event $t^{o}_k$ detected and stage $k{+}1$ exists}
     \STATE $k\leftarrow k{+}1$; move the arm to the demonstrated end-of-stage pose $+\,\Delt_k$; $\delta\vu\leftarrow\delta\vu_k$
  \ENDIF
\ENDFOR
\end{algorithmic}
\end{algorithm}

\subsection{Assumptions and Cost}
\label{sec:system}
\Ours{} thus requires (i) a third-person camera calibrated once per workcell, (ii) a horizontal support on which the object is grasped at the demonstrated height, (iii) demonstrations that log the gripper position and command, and (iv) a localiser for the object and destination phrases, but no depth camera, object pose, manual annotation, planner or retraining. Its cost per episode is one localiser pass over the first frame and one image shift per frame.

\section{Simulation Experiments}
\label{sec:exp}

The simulation experiments examine whether the correction works (Section~\ref{sec:main}), why it works (Section~\ref{sec:mechanism}), when it breaks down (Sections~\ref{sec:envelope} and~\ref{sec:stress}), whether it holds under other perturbations and for other policies (Section~\ref{sec:plus}), and what it costs (Section~\ref{sec:cost}). The benchmark and the frozen policies are public, so every baseline can be reproduced.

\subsection{Set-Up}
\label{sec:setup}
\subsubsection{Benchmark}
We use the four relocation suites of LIBERO-Pro \cite{liberopro2025} (\textit{object}, \textit{spatial}, \textit{goal}, \textit{long}; ten tasks each), in which two to four objects of every task exchange their starting regions, so that the instructed object and, on \textit{spatial} and \textit{goal}, the placement surface move by \SIrange{27}{60}{cm}. The other perturbation axes of LIBERO-Pro do not move objects and are therefore not used. The four relocation suites are used to evaluate OOD performance, while the four standard suites are used to measure ID performance retention. Other perturbations are taken from LIBERO-Plus \cite{fei2025liberoplus}.

\subsubsection{Protocol and Statistics}
The main table follows the official protocol, which uses all 50 initial states of every task (500 episodes per suite), while seed robustness is evaluated on ten initial states per task under three policy-noise seeds. Every evaluation is paired: the frozen and the wrapped policy see identical initial states and policy noise, so a discordant episode is either gained (frozen fails, wrapped succeeds) or lost. We report gained and lost counts with an exact binomial test on them and a 95\,\% bootstrap interval over tasks, following Sawada and Kasahara \cite{sawada2026paired}. Baseline rates are our own measurements of the released checkpoints (our frozen \pizf{} scores 46\,\% on \textit{spatial} relocation against the 20\,\% reported in \cite{liberopro2025}; the other suites agree).

\subsubsection{Policies and Localisers}
The frozen policies are the released LIBERO checkpoints of \pizf{}, \piz{} \cite{pi05,black2024pi0} and \oft{} \cite{kim2025oft}, plus a diffusion policy \cite{chi2023diffusion} and an ACT policy \cite{zhao2023act} trained from scratch per suite. The localiser is OWLv2 \cite{minderer2023owlv2} fine-tuned on the first frames of the demonstrations, and all parameters, including $\tau=\SI{4}{cm}$, are kept fixed throughout.

\subsection{Main Result}
\label{sec:main}

\begin{table}[!t]
\centering
\caption{Success Rates (\%) of Frozen \pizf{} With and Without \ours{} on the OOD LIBERO-Pro Relocation Suites and the ID Standard Suites.}
\label{tab:main}
\footnotesize
\setlength{\tabcolsep}{3pt}
\resizebox{\columnwidth}{!}{%
\begin{tabular}{|l|c|c|c|c|}
\hline
 & \textbf{\textit{object}} & \textbf{\textit{spatial}} & \textbf{\textit{goal}} & \textbf{\textit{long}} \\
\hline
\multicolumn{5}{|l|}{OOD relocation, official protocol, $n=500$ per suite} \\
\hline
\pizf{} (frozen) & 16.2 & 46.2 & 33.8 & 7.4 \\
\pizf{} + \ours{} & \textbf{74.0} & \textbf{69.6} & \textbf{49.8} & \textbf{16.8} \\
gained / lost & 291 / 2 & 132 / 15 & 94 / 14 & 56 / 9 \\
$p$; gain CI & $10^{-84}$; [34, 79] & $10^{-24}$; [5, 45] & $10^{-15}$; [2, 33] & $10^{-9}$; [$-1$, 22] \\
\hline
\multicolumn{5}{|l|}{ID performance retention, three seeds} \\
\hline
\pizf{} (frozen) & 98.7 & 99.7 & 98.7 & 92.0 \\
\pizf{} + \ours{} & 97.7 & 99.3 & 98.7 & 92.7 \\
\hline
\end{tabular}}
\end{table}

Table~\ref{tab:main} gives the main result; gained and lost are the discordant pairs, $p$ is the exact binomial test on them, and the interval is the 95\,\% task-clustered bootstrap of the gain. Under the official protocol, \ours{} improves the OOD success rates of frozen \pizf{} by 58, 23, 16 and 9 percentage points on the four relocation suites, almost entirely in one direction (573 episodes gained, 40 lost, over 2000 pairs). Three ten-state seeds give 74.0$\pm$2.0, 64.7$\pm$1.5, 53.3$\pm$3.1 and 21.3$\pm$2.1 against frozen 17.3$\pm$1.5, 44.7$\pm$3.5, 34.0$\pm$1.7 and 6.7$\pm$2.3. On \textit{object}, seven of the ten tasks improve from 0--34\,\% to 78--100\,\%, while the two tasks that remain low are those whose instructed object has a look-alike (ketchup and barbecue sauce, pudding and ketchup), on which the localiser selects the wrong object. On \textit{spatial} and \textit{goal}, the gains concentrate on the tasks whose placement surface moved (\textit{spatial} tasks 1, 7 and 9 improve from 12/4/0 to 86/66/80), which confirms the importance of the placement-side correction. On \textit{long}, the only suite with several gripper cycles, two tasks improve (52 to 98\,\%, 0 to 36\,\%) while eight stay near zero even with exact displacements; the confidence interval touches zero, so we treat this result as suggestive only.

The improvement in OOD performance comes with no measurable loss in ID performance. On the standard suites, the paired difference remains within $\pm1$ point in every seed, because on the demonstrated layouts the detected object falls inside the threshold and the wrapper does not act (one standard-suite episode in 300 is lost in the threshold sweep below).

\subsection{Ablations and Controls}
\label{sec:mechanism}
\begin{figure}[!t]
\centering
\includegraphics[width=\columnwidth]{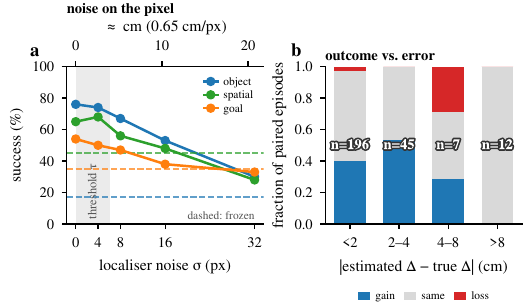}
\caption{Localiser error. (a) Success against Gaussian noise on the detected pixels; dashed lines are the frozen policy, the shaded band the threshold. (b) Paired outcome of every episode against the error of its displacement estimate.}
\label{fig:mech}
\end{figure}

\begin{table}[!t]
\centering
\caption{Ablations and Same-Input Controls on \pizf{} (Ten Initial States per Task, First Seed; Success \%).}
\label{tab:ablation}
\footnotesize
\setlength{\tabcolsep}{3pt}
\resizebox{\columnwidth}{!}{%
\begin{tabular}{|c|l|c|c|c|}
\hline
 & \textbf{Variant} & \textbf{\textit{object}} & \textbf{\textit{spatial}} & \textbf{\textit{goal}} \\
\hline
\multirow{7}{*}{shifts}
 & none & 17 & 45 & 35 \\
 & image only, oracle $\Delt$ & 32 & 44 & 15 \\
 & start pose only, oracle $\Delt$ & 66 & -- & -- \\
 & start pose + image, oracle $\Delt$ & 78 & 46 & 24 \\
 & \quad + placement-side shift, oracle & 82 & 71 & 48 \\
 & placement: carry only (detected) & -- & 71 & 53 \\
 & placement: image only (detected) & -- & 43 & 44 \\
\hline
\multirow{3}{*}{localiser}
 & Qwen3-VL-32B zero-shot boxes & 58 & 42 & 40 \\
 & OWLv2 ft, grasp point only & 78 & 45 & 38 \\
 & OWLv2 ft, grasp + release & \textbf{76} & \textbf{65} & \textbf{54} \\
\hline
\multirow{5}{*}{same input}
 & scripted pick-and-place, no policy & 53 & 34 & 30 \\
 & transport \emph{to} object, true image & 73 & 68 & 32 \\
 & transport \emph{to} object + image shift & 71 & 68 & 39 \\
 & shift \emph{by} displacement, true image & 62 & 71 & 50 \\
 & shift \emph{by} displacement + image (\ours{}) & \textbf{76} & 65 & \textbf{54} \\
\hline
\multirow{2}{*}{train}
 & relocation augmentation, fine-tuned & 35 & 55 & 31 \\
 & grasp-point head + $\Delt$ token & 21 & 48 & 28 \\
\hline
\end{tabular}}
\end{table}

\subsubsection{Which Shift Carries the Effect}
The first block of Table~\ref{tab:ablation} uses the simulator's true displacement (``oracle''), which the method itself never sees, so that only the intervention varies, and thereby tests design decision (i) of Section~\ref{sec:principle}. Shifting the image alone recovers a quarter of the gap on \textit{object} and nothing on the other suites, whereas shifting the start pose alone recovers most of it (66), and both shifts together reach 78, which the full system with detected points matches (76). Applying both corrections a second time at gripper closure, for the placement surface, raises \textit{spatial} from 46 to 71 and \textit{goal} from 24 to 48. On the placement side as well, the carry provides most of the gain: with detected points, the carry alone gives 71/53, the image switch alone 43/44, both 65/54 and neither 45/38 (pick-side correction kept in all four). Moving the third-person camera in the simulator instead of shifting its image, or filling the vacated strip with grey or a mirror image, changes the results by no more than 3 points.

\subsubsection{Same-Input Controls}
The third block keeps the detected points and varies how they are used. A scripted pick-and-place on the detected points, without any policy, reaches 53/34/30, which exceeds the frozen policy on \textit{object} but falls behind it on tasks where plates, drawers and stoves require the demonstrated motion. Moving the start pose \emph{to} the detected object, as ReGuide does \cite{zhang2026reguide}, matches \ours{} on \textit{object} and \textit{spatial} but loses 22 points on \textit{goal} (32 vs 54), with or without the image shift, because hovering over the object discards the demonstrated approach. Removing the image shift costs 14 points on \textit{object} (62 vs 76) and 4 on \textit{goal}, and gains 6 on \textit{spatial} (71 vs 65). The image shift thus helps where look-alike objects surround the target and is neutral or slightly harmful elsewhere, consistent with Section~\ref{sec:residual}.

\subsubsection{The Localiser Is the Ceiling}
The second block replaces the true displacement by detected points. A zero-shot vision-language model (VLM) \cite{qwen3vl2025} and the fine-tuned localiser give 58 and 78 on \textit{object}, the latter matching the oracle; adding the release model moves \textit{spatial} and \textit{goal} by 20 and 16 points. A localisation head trained on the same gripper-event labels inside the policy's own frozen vision trunk reaches 61/59/39 and costs ten points of \textit{object} retention, because it confuses look-alikes, so the external localiser remains the better choice.

\subsubsection{Changing the Policy Instead of Its Input}
The last block lists the results obtained by training on the same checkpoints. Relocation augmentation with the actions transformed accordingly \cite{mandlekar2023mimicgen} gains 18 and 10 points on \textit{object} and \textit{spatial} and loses 12 under camera-viewpoint changes, the off-target cost of vision tuning \cite{xu2026vlaretain}. A grasp-point head with the displacement injected as a token or through adaptive normalisation changes the suites by $+4$, $+3$ and $-7$ points (21/48/28), because the action head of the fine-tuned policy does not read it. Neither variant approaches the improvement obtained by correcting the inputs of the frozen policy.

\subsection{Operating Envelope}
\label{sec:envelope}
\begin{figure*}[!t]
\centering
\includegraphics[width=\textwidth]{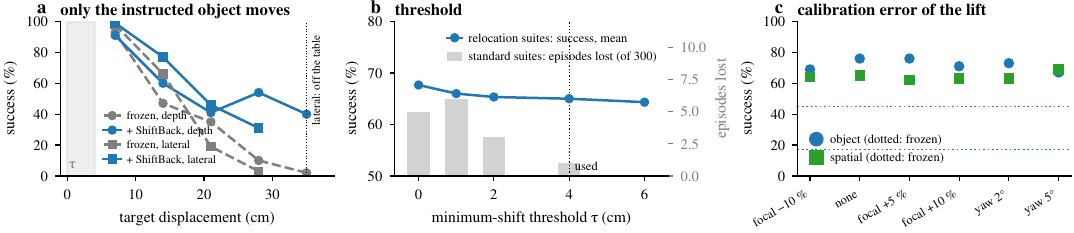}
\caption{Operating envelope. (a) Success on \textit{object} when only the instructed object moves, in depth (circles) and sideways (squares), displacement from the simulator. (b) Threshold $\tau$: mean relocation success (line) and standard-suite episodes of 300 turned into failures (bars). (c) Relocation success with a wrong camera matrix in the lift; dotted: frozen policy.}
\label{fig:envelope}
\end{figure*}

\subsubsection{Localiser Error}
Fig.~\ref{fig:mech}a adds Gaussian noise to the detected pixels (error term (i) of Section~\ref{sec:lift}). With $\sigma=4$\,px ($\approx$\SI{2}{cm}), the results remain unchanged; at 8\,px the gain on \textit{object} is still 50 points and 11--12 elsewhere; at 16\,px \textit{object} keeps 36 points while the other suites return to baseline. At 32\,px ($\approx$\SI{16}{cm}) the intervention hurts \textit{spatial} by 17 points, because the start pose lands on the wrong side of a neighbouring object, an error the threshold cannot catch. The median error of the fine-tuned localiser is about one pixel. Fig.~\ref{fig:mech}b sorts the paired outcomes by the error of the displacement estimate. Below \SI{4}{cm}, the method gains in 103 of 241 pairs and loses in 5, whereas above \SI{8}{cm}, where the detector has picked a look-alike, it neither gains nor loses.

\subsubsection{Displacement}
Fig.~\ref{fig:envelope}a moves only the instructed object of each \textit{object} task, by 7 to \SI{35}{cm} in depth and 7 to \SI{28}{cm} sideways (\SI{35}{cm} leaves the table), with the displacement taken from the simulator. The frozen \pizf{} absorbs \SI{7}{cm} (93 and 98 against 99), which places the displacement the policy absorbs on its own, the upper bound on $\tau$ of Section~\ref{sec:threshold}, between 7 and \SI{14}{cm}; at \SI{21}{cm}, it retains 35 and 19, and beyond that almost nothing. The wrapped policy stays at 40 to 60 points up to \SI{35}{cm} in depth, but decreases with distance although the displacement is exact, because assumption (b) of Proposition~\ref{prop:exact} fails: the image shift that moves the target back also moves every other object. At \SI{14}{cm}, where the frozen policy still often succeeds, the correction loses episodes as well as gaining them (25 gained against 12 lost in depth, 27 against 16 sideways); from \SI{21}{cm} onwards, no further episodes are lost. In the relocation suites, where every object moves, the losses are the 0.4 to 3\,\% per suite of Table~\ref{tab:main}.

\subsubsection{Calibration Error}
Fig.~\ref{fig:envelope}c perturbs the matrix of the third-person camera used by the lift, while the simulator renders with the true one (error term (iii) of Section~\ref{sec:lift}). A focal length wrong by $+5$, $+10$ and \SI{-10}{\percent} leaves \textit{object} at 76, 71 and 69 against 76, and \textit{spatial} within 3 points of 65; a yaw error of $2^\circ$ and $5^\circ$ gives 73 and 67 on \textit{object}, 63 and 69 on \textit{spatial}. The method tolerates these errors because the displacements are large: \SI{10}{\percent} of \SI{25}{cm} is \SI{2.5}{cm} and $5^\circ$ turns it by \SI{2.2}{cm}, inside the \SI{7}{cm} the policy absorbs; an error in the camera's position does not enter. On the robot, the same \SI{10}{\percent} on a \SI{20}{cm} shift is \SI{2}{cm}, the whole tolerance of the fine-tuned policy, so the calibration there must be accurate to within a few percent.

\subsubsection{Threshold}
Fig.~\ref{fig:envelope}b sweeps $\tau$ from 0 to \SI{6}{cm}, with 100 paired episodes per suite. On the relocation suites, every exchange exceeds \SI{6}{cm}, so the wrapper acts at every $\tau$ and the mean over the three suites moves only from 68 to 64. On the standard suites, the measured displacement consists only of jitter and localiser error: at $\tau=0$ and \SI{1}{cm} the wrapper turns 5 and 6 of 300 successes into failures, at \SI{2}{cm} 3, at \SI{4}{cm} 1 and at \SI{6}{cm} none. The window for $\tau$ of Section~\ref{sec:threshold} thus runs from about \SI{2}{cm} (at most 1\,\% of standard-suite episodes lost) to beyond \SI{7}{cm} in simulation, and \SI{4}{cm} lies inside this window.

\subsection{Rotation and Height of the Part}
\label{sec:stress}
We test two departures from assumption (b) of Proposition~\ref{prop:exact} that the method does not model, on the \textit{object} tasks with the instructed object moved by \SI{14}{cm} in depth as in Fig.~\ref{fig:envelope}a (100 paired episodes each). Turning the object additionally by $45^\circ$ or $90^\circ$ about the vertical axis lowers the frozen \pizf{} from 47 to 38 and 32\,\%, and \Ours{} with detected points raises these results to 62 and 50\,\%, a larger gain than without rotation (47 to 56\,\%), although the localiser error grows from 1.8 to about \SI{3}{cm}. A rotation of $90^\circ$ at the demonstrated place, by contrast, lowers the frozen policy from 99 to 74\,\%, and \Ours{}, which detects no displacement, leaves it at 73\,\%. The correction thus removes the failure caused by the displacement, whereas the failure caused by the rotation is left to the policy. For the height test, the object rests on one or three stacked boxes, which raise its grasp point by 1.9 and \SI{5.6}{cm}; six tasks (60 episodes) are used, since four objects do not rest stably on the boxes. With the exact pixel of the object, the start pose is then displaced by 3.1 and \SI{9.9}{cm}, as predicted by the bias $h\,d/(H-z_g)$ of Section~\ref{sec:lift}. At \SI{1.9}{cm}, \Ours{} still raises success from 47 to 70\,\%; at \SI{5.6}{cm}, it lowers success from 38 to 22\,\% ($p=0.02$), mostly through failures at release. A height difference of about \SI{2}{cm} is therefore tolerated, whereas a higher support requires its height to be known, for instance from a depth measurement.

\subsection{Other Perturbations and Other Policies}
\label{sec:plus}
\subsubsection{LIBERO-Plus}
When the perturbation is not a relocation, the wrapper should not act, and indeed it does not: under the background and lighting changes of LIBERO-Plus \cite{fei2025liberoplus} (600 paired episodes) the localiser reports the object within the threshold and only three episodes differ. On the layout dimension, graded displacements are gained at every level, more at larger ones (\textit{object} level~5: 52.5 to 62.5). Added distractors, against which the frozen policy is already robust, can only cause losses; on \textit{spatial}, 33 of the 40 lost episodes are frames on which the localiser, asked for ``the bowl on the stove'', answered with an added object.

\begin{table}[!t]
\centering
\caption{Other Frozen Policies: Success (\%) With Gained/Lost Counts on the Relocation Suites, and Retention on the Three Standard Suites.}
\label{tab:backbones}
\footnotesize
\setlength{\tabcolsep}{3pt}
\resizebox{\columnwidth}{!}{%
\begin{tabular}{|l|c|c|c|c|}
\hline
\textbf{Policy} & \textbf{\textit{object}} & \textbf{\textit{spatial}} & \textbf{\textit{goal}} & \textbf{Retention} \\
\hline
\piz{} & 0 & 8$\pm$1 & 15$\pm$1 & 97 / 99 / 95 \\
\piz{} + \ours{} & 27$\pm$3 (80/0) & 16$\pm$3 (26/2) & 19$\pm$1 (14/0) & 95 / 97 / 96 \\
\hline
\oft{} & 0 & 25 & 1 & 98 / 100 / 97 \\
\oft{} + \ours{} & 32 (32/0) & 44 (19/0) & 3 (2/0) & 98 / 100 / 97 \\
\hline
Diffusion (scratch) & 0 & 0 & 0 & 98 / 97 / 93 \\
Diffusion + \ours{} & 10$\pm$1 (29/0) & 29$\pm$1 (88/0) & 7$\pm$2 (22/0) & 94 / 93 / 93 \\
\hline
ACT (scratch) & 0 & -- & -- & 98 / -- / -- \\
ACT + \ours{} & 15 (15/0) & -- & -- & 94 / -- / -- \\
\hline
\end{tabular}}
\end{table}
\subsubsection{Other Policies}
The wrapper applies without modification to any policy that accepts the same inputs (Table~\ref{tab:backbones}). In that table, \piz{} and the diffusion policy are means over three policy-noise seeds, \oft{} and ACT are deterministic, and the two policies trained from scratch read the arm state, so the wrapper shifts their state as well (design decision (iii) of Section~\ref{sec:principle}). On \piz{}, which achieves no success on \textit{object} relocation, the wrapper gains 27, 8 and 4 points over three seeds (120 episodes gained against 2 lost) and loses 11 of 900 standard-suite episodes against 2 gained, a one-to-two-point retention cost that \pizf{} does not pay. On \oft{}, it gains 32 and 19 points on \textit{object} and \textit{spatial} and nothing on \textit{goal}. The diffusion and ACT policies, trained from scratch per suite, achieve no success on any relocation suite. For these policies, the same grasp points recover 10, 29 and 7 points over three seeds for the diffusion policy (139 relocation episodes gained, none lost) and 15 for ACT, at a retention cost of about four points on \textit{object} and \textit{spatial} and none on \textit{goal}. Their remaining failures are complete pick-and-place motions at the wrong place, which suggests that they have memorised more than the object's position, plausibly the appearance of the arm itself (Section~\ref{sec:residual}).

\subsection{Cost}
\label{sec:cost}
The method adds one localiser pass per episode and the start servo, which increases the time per policy step by approximately 20\,\%, while successful episodes finish in about half the frames of the frozen policy's timeouts. 

\section{Real-Robot Experiments}
\label{sec:real}

\subsection{Set-Up}
\subsubsection{Workcell and Task}
The workcell consists of a Franka FR3 arm with a two-finger gripper, a third-person RGB camera fixed in front of the table, and a wrist camera mounted on the gripper. The task is ``put the tape on the plate'', which is the policy's training instruction: a roll of tape (\SI{1.6}{cm} tall) is grasped and released on a black tray \SI{21}{cm} away (the ``plate''); a mug, a brush and a wooden block are distractors.

\subsubsection{Demonstrations and Policy}
Forty demonstrations were recorded in one layout, with the tape returned to within \SI{\pm1}{cm} of the same spot. The frozen policy is \pizf{} fine-tuned on these demonstrations, and it reads the third-person image, the wrist image and the instruction. Neither the policy nor its training data was modified for \Ours{}.

\subsubsection{Camera and Localiser}
The third-person camera was calibrated to the robot from the demonstrations themselves: the logged gripper positions and the pixels at which the gripper appears in the corresponding frames determine the projection, so no calibration target was needed. The localiser is OWLv2 \cite{minderer2023owlv2} without fine-tuning, which found the tape and the tray in the first frames of all 40 demonstrations.

\subsubsection{Conditions and Protocol}
We evaluate three layouts (illustrated in Fig.~\ref{fig:method}): the demonstrated layout; the tape and the brush exchanged, which moves the tape 7 to \SI{14}{cm} towards the robot (\SI{10.6}{cm} on average by the localiser); and the tray moved \SI{8.8}{cm} along the table by the localiser's measure while the tape stays. Each condition was run ten times with each method, and a trial counts as a success when the tape rests on the tray. All parameters are identical to those used in simulation.

\subsection{Results}
\begin{table}[!t]
\centering
\caption{Real-Robot Successes Over Ten Trials per Condition ($p$ From Fisher's Exact Test).}
\label{tab:real}
\footnotesize
\begin{tabular}{|l|c|c|c|}
\hline
\textbf{Condition} & \textbf{Frozen \pizf{}} & \textbf{+ \ours{}} & \textbf{$p$} \\
\hline
demonstrated & 5/10 & 7/10 & 0.65 \\
object exchanged & 1/10 & 7/10 & 0.020 \\
tray moved & 0/10 & 7/10 & 0.003 \\
\hline
\end{tabular}
\end{table}

Table~\ref{tab:real} reports the results. In the demonstrated layout, the two methods perform similarly ($p=0.65$), whereas with the tape exchanged and with the tray moved the frozen policy succeeds in 1 and 0 of ten trials and \ours{} in seven ($p=0.02$ and 0.003). In the last layout, the tape itself remains at its demonstrated position, so the grasp is not corrected, and the entire gain comes from the placement-side correction, i.e., the carry at gripper closure and the switch of the image shift to the tray's offset. With \ours{}, success rates on both OOD layouts thus recover to the level achieved on the ID layout, requiring only target localisation and additional arm motions rather than new demonstrations and retraining.

\section{Limitations and Conclusion}
\label{sec:limits}
Besides the limits on rotation and height measured in Section~\ref{sec:stress}, \Ours{} requires a third-person camera that stays at its calibrated pose, so a change of viewpoint is out of scope. 
It corrects only the start of each gripper stage, so on the long-horizon suite eight of ten tasks remain near zero even with exact displacements. 
Target localisation also remains a challenge, particularly when the instructions are relational and visually similar objects are present. If the detector selects the wrong object, the displacement threshold cannot distinguish the localisation error from an actual layout change.
Finally, our real-world experiments are currently limited to one task, three layouts, and ten trials per condition.

Learned manipulation policies often struggle to generalise to out-of-distribution spatial layouts, even when the underlying manipulation task remains unchanged.
In this work, we propose \Ours{} to address this problem by jointly adjusting the robot's pose and third-person visual observations during grasping and placement, without retraining the policy. 
Across the four LIBERO-Pro relocation suites, \Ours{} improves the success rates of \pizf{} from 16/46/34/7\,\% to 74/70/50/17\,\% with no measurable loss on the original layouts, and also improves four other manipulation policies. 
On a Franka robot, \Ours{} increases successful trials from 1/10 to 7/10 when the object is relocated and from 0/10 to 7/10 when the placement target is relocated.
These results suggest that learned manipulation skills remain applicable beyond the layouts encountered during training, and that part of the generalisation gap can be addressed by correcting the spatial conditions under which the policy operates rather than retraining the policy.
Future work will focus on more reliable target localisation and extending the method to object rotations and vertical translations.

\bibliographystyle{IEEEtran}
\bibliography{refs}

\vfill

\end{document}